\documentclass[journal,10pt]{IEEEtran}
\ifdefined\pdfminorversion\pdfminorversion=7\fi

\newif\ifanonymous
\anonymousfalse

\usepackage[T1]{fontenc}
\usepackage[utf8]{inputenc}
\usepackage{cite}
\usepackage{amsmath,amssymb,bm,dsfont}
\usepackage{graphicx}
\usepackage[table]{xcolor}
\usepackage{booktabs,multirow,makecell,tabularx}
\usepackage[ruled,vlined,linesnumbered]{algorithm2e}
\SetKwInput{kwParameters}{Parameters}
\SetKwInput{kwHyperparameters}{Hyperparameters}
\SetKwComment{Comment}{// }{}
\SetAlFnt{\footnotesize}
\SetAlCapFnt{\footnotesize}
\SetAlCapNameFnt{\footnotesize}
\SetInd{0.5em}{0.6em}
\SetAlgoHangIndent{0.8em}
\newsavebox{\TopoKinTableBox}
\usepackage{stfloats}
\usepackage{microtype}
\usepackage[hidelinks,unicode]{hyperref}

\renewcommand{\theenumi}{\alph{enumi}}

\newif\ifshowrevisioncolors
\showrevisioncolorstrue
\DeclareRobustCommand{\revadded}[1]{{\ifshowrevisioncolors\color{black}\fi #1}}

\begin{document}

\title{TopoKin: Multi-agent traffic simulation via topology-guided attention and kinematics-constrained tokenization}

\ifanonymous
\author{Anonymous authors}
\hypersetup{pdfauthor={}}
\else
\author{Shiyu~Fang, Haotian~Shi, Zirui~Li, Qihang~Huang, Zhan~Chen, Yuhao~Yang,\\
Jie~Sun, Peng~Hang, Guoyang~Qin, Chen~Lv, and~Jian~Sun%
\thanks{This work was supported in part by the Interdisciplinary Disciplines Breakthrough Plan of the Ministry of Education of China (No.JYB2025XDXM123), the National Natural Science Foundation of China (52125208, 52302502).}%
\thanks{Shiyu Fang, Haotian Shi, Yuhao Yang, Jie Sun, Peng Hang, Guoyang Qin, and Jian Sun are with the Key Laboratory of Road and Traffic Engineering of the State, Ministry of Education, Tongji University, Shanghai, 201804, China.}%
\thanks{Shiyu Fang, Zirui Li, Qihang Huang, Zhan Chen, and Chen Lv are with the School of Mechanical and Aerospace Engineering, Nanyang Technological University, 639798, Singapore.}%
\thanks{Corresponding author: Guoyang Qin (e-mail: 2015qgy@tongji.edu.cn).}}
\hypersetup{pdfauthor={Shiyu Fang, Haotian Shi, Zirui Li, Qihang Huang, Zhan Chen, Yuhao Yang, Jie Sun, Peng Hang, Guoyang Qin, Chen Lv, Jian Sun}}
\fi
\hypersetup{pdftitle={TopoKin: Multi-agent traffic simulation via topology-guided attention and kinematics-constrained tokenization}}

\maketitle

\begin{abstract}
Multi-agent traffic simulation (MATS) transforms recorded driving data into interactive closed-loop environments, enabling scalable training and evaluation of autonomous driving systems. 
\revadded{Recent methods increasingly adopt tokenized autoregressive generation for MATS, but two limitations still constrain simulation realism: a finite vocabulary optimized for average reconstruction error over-allocates capacity to frequent maneuvers and under-represents rare, safety-critical ones; and inter-agent attention based on Euclidean proximity misses coordination dependencies imposed by road topology. To address these limitations, we propose TopoKin, a unified framework that augments existing autoregressive simulators with two complementary refinements while preserving their backbone architectures and original next-token training objectives. First, the motion-vocabulary refinement redistributes vocabulary capacity from frequent low-error maneuvers toward rare high-error ones through symmetry augmentation, shape-based compression, and kinematic filtering. Second, the topology refinement replaces distance-based agent pairing with conflict-aware attention derived from downstream lane connectivity. By incorporating these two refinements, TopoKin achieves a 1.0\% relative gain in the Realism Meta Metric (RMM) and a 10.4\% reduction in minimum average displacement error (minADE) over SMART on the Waymo Open Motion Dataset, with a 19.4\% reduction in the most challenging scenes. Ablation studies support the complementary benefits of the two refinements, while transfer to CATK and TrafficBots and zero-shot evaluation on four additional datasets provide further evidence of applicability across models and domains.}
\end{abstract}

\begin{IEEEkeywords}
Multi-agent traffic simulation, Tokenized autoregressive modeling, Traffic-domain priors, Conflict topology, Motion vocabulary
\end{IEEEkeywords}

\section{Introduction}

Autonomous driving has long been trained and validated using open-loop replay, in which the vehicle under test is driven through a recorded scene while every other agent follows a preset trajectory without reacting~\cite{Suo2021TrafficSim,Montali2023WOSAC}. Replay offers clear benefits: data can be collected abundantly from the real world or through simulation, and it scales the development of perception, prediction, and planning systems~\cite{Kalra2016DrivingSafety,Montali2023WOSAC}. However, replay differs from deployment, where agents continuously respond to one another. By decoupling the vehicle from this mutual influence, replay removes the interactions, feedback, and cascading effects that govern safety at scale~\cite{Bergamini2021SimNet,Suo2021TrafficSim}. It therefore cannot establish AVs' performance among reactive agents. Multi-agent traffic simulation (MATS), which generates reactive traffic rather than replaying it, is therefore needed~\revadded{\cite{Suo2021TrafficSim,Montali2023WOSAC,Gulino2023Waymax,Li2022MetaDrive}}.

However, building MATS is far from easy. Conventional simulators are already reactive: rule-based agents accelerate, yield, and brake in response to one another~\cite{Suo2021TrafficSim}. Yet these simulators are unrealistic in two ways. First, their behavior is hand-specified rather than learned, so they handle the rare, context-dependent behaviors that determine safety poorly~\cite{Suo2021TrafficSim,Bergamini2021SimNet}. Second, their interactions are predefined, so the resulting dynamics reflect what the designer anticipated rather than what emerges from the agents~\cite{Sun2022InterSim}. MATS must instead learn behavior from real data and allow interactions to emerge~\cite{Bergamini2021SimNet,Suo2021TrafficSim,Zhang2023TrafficBots, 10529605}. This is difficult because each agent’s future may depend on the behaviors of other agents: behaviors must be generated jointly, while errors in one agent’s prediction propagate to others and compound throughout the rollout~\revadded{\cite{Suo2021TrafficSim,Montali2023WOSAC,Zhang2024CATK,Huang2023GameFormer}}. Realism must hold not only marginally but also jointly, and achieving this alongside long-horizon consistency at scale poses substantial challenges~\cite{Montali2023WOSAC}.

\revadded{Tokenized autoregressive simulation (TAS) has emerged as a scalable approach to MATS~\cite{Wu2024SMART,Zhou2024BehaviorGPT}. It represents short-horizon motion segments as tokens from a finite vocabulary and generates multi-agent trajectories by successively predicting each agent's next token conditioned on the evolving scene~\cite{Seff2023MotionLM,Philion2024Trajeglish,Wu2024SMART}. This formulation supports the generation of diverse, interacting behaviors through discrete sequence modeling. However, realistic traffic simulation also requires coverage of long-tail behaviors relevant to autonomous driving evaluation and coordinated motion among agents throughout rollout. These requirements raise two challenges.}

{
\begin{enumerate}
    \item \revadded{\textbf{Covering long-tail behaviors within a finite vocabulary.} Long-tail traffic scenarios are important for evaluating autonomous driving safety and robustness, yet their key behaviors are infrequent in driving data. Motion variants needed for these behaviors are underrepresented in data-driven vocabularies, restricting motion choices and potentially causing accumulated deviations and implausible rollouts. 
    The challenge is to retain these alternatives within a finite vocabulary while accurately representing common motions. This is not merely a data imbalance issue: a vocabulary optimized for average reconstruction error systematically allocates most capacity to frequent low-error maneuvers, leaving rare high-error behaviors under-represented exactly where simulation fidelity matters most for safety.}
    \item \revadded{\textbf{Modeling inter-agent influence for coordinated motion.} MATS requires modeling inter-agent influence to generate coordinated behavior~\cite{Suo2021TrafficSim,Sun2022InterSim}. Existing methods commonly select agents for information exchange based on Euclidean distance~\cite{Wu2024SMART,Zhang2024CATK}, which can overlook dependencies imposed by road connectivity and potential path conflicts~\cite{Liang2020LaneGCN,Sun2022M2I}. Distant agents may still need to coordinate at downstream merging or crossing regions. Omitting these relations can leave agents insufficiently responsive to one another, reducing interaction realism.}
\end{enumerate}
}

 \revadded{To address these challenges, we propose TopoKin, which incorporates a motion prior and a topology prior into TAS. The motion prior refines a finite vocabulary to improve maneuver coverage while screening type-inconsistent primitives. The topology prior identifies potential conflicts among agents' reachable downstream lanes and supplements proximity-based relations with the corresponding agent pairs. Together, they broaden the motion alternatives available to each agent and the interaction information used to choose among them, supporting plausible motion and multi-agent coordination.}
 \revadded{We evaluate TopoKin on the Waymo Open Motion Dataset (WOMD)~\cite{Ettinger2021WOMD,Montali2023WOSAC} and conduct zero-shot evaluation on four additional datasets. Our contributions are summarized as follows:}

{
\begin{enumerate}
    \item \revadded{A motion-vocabulary refinement that redistributes capacity within a fixed-size vocabulary: by elevating the representation of rare maneuvers and consolidating redundant frequent ones, it reduces reconstruction error in safety-critical scenarios at the cost of minor increases in common maneuvers.}
    \item \revadded{A conflict-topology attention that replaces distance-based agent pairing with road-connectivity-based pairing, capturing coordination requirements that arise from downstream lane conflicts rather than spatial closeness alone.}
    \item \revadded{An empirical evaluation demonstrating complementary and transferable gains, with cross-backbone and zero-shot experiments showing that both refinements generalize beyond the base setting.}
\end{enumerate}
}

The paper is organized as follows. Section~\ref{sec:related-work} reviews the related literature. Section~\ref{sec:problem-formulation} formulates tokenized multi-agent traffic simulation. Section~\ref{sec:method} presents TopoKin and its two traffic-domain priors. Section~\ref{sec:experiments} reports the experimental evaluation, and Section~\ref{sec:conclusion} concludes the paper and outlines future work.

\section{Related work}
\label{sec:related-work}

\subsection{Generative multi-agent traffic simulation}

Generative MATS learns traffic behavior from driving logs to simulate agents that respond to evolving scenes, providing an interactive alternative to fixed trajectory replay~\cite{Bergamini2021SimNet,Suo2021TrafficSim}. Existing approaches learn state transitions, behavior distributions, or hierarchical driving policies from observed traffic episodes~\cite{Bergamini2021SimNet,Xu2022BITS}. TrafficSim uses a latent-variable model to represent multi-agent behavior~\cite{Suo2021TrafficSim}, while TrafficBots conditions motion on destinations and latent behavioral styles to generate diverse traffic behaviors~\cite{Zhang2023TrafficBots}. Conditional diffusion models generate future trajectories through iterative denoising, with conditioning or inference-time guidance allowing the generated behavior to be adjusted~\revadded{\cite{Zhong2023CTG,Zhong2023CTGPlus,Huang2024VBD,Jiang2023MotionDiffuser,Niedoba2023DJINN}}. More recent work explores masked reconstruction of noisy motion sequences to support traffic generation under different conditioning settings~\cite{Huang2025MDG}. 

\subsection{Tokenized autoregressive traffic simulation}

TAS represents continuous motion as discrete motion tokens and generates trajectories by predicting subsequent tokens~\cite{Seff2023MotionLM,Philion2024Trajeglish}. MotionLM formulates multi-agent forecasting as language modeling, capturing dependencies among agents' future motions through autoregressive generation~\cite{Seff2023MotionLM}. SMART further discretizes motion and map information and uses next-token prediction for scalable multi-agent simulation~\cite{Wu2024SMART}. Related work improves trajectory discretization and closed-loop training, respectively refining motion representation and adapting policies to states encountered during their own rollouts~\cite{Philion2024Trajeglish,Zhang2024CATK}. Alongside advances in model architecture and training, vocabulary coverage and the information exchanged among agents remain important for traffic simulation.

For motion coverage, methods based on motion-segment vocabularies select a finite set of representative motions from observations to approximate continuous trajectories with low discretization error~\cite{Philion2024Trajeglish,Wu2024SMART}. Vocabulary quality also involves a trade-off between coverage and utilization. Recent tokenizer research identifies insufficient coverage and noise sensitivity in data-driven vocabularies, whereas broader rule-based coverage can introduce poorly utilized tokens~\cite{Zhang2026TrajTok}. TrajTok addresses this trade-off by combining rule-based vocabulary candidates with data-driven filtering and selection, highlighting the role of vocabulary design in behavior generation~\cite{Zhang2026TrajTok}. Meanwhile, studies of long-tail scenario generation highlight the value of infrequent, challenging traffic situations for evaluating and improving autonomous driving systems~\cite{Rempe2022STRIVE,Huang2024VBD}. This motivates examining whether a finite vocabulary preserves the motion variants needed across different scenarios, including those that occur infrequently but matter for simulation. Average reconstruction accuracy alone does not establish whether these alternatives are adequately represented; vocabulary evaluation should also consider the available motion choices.

Inter-agent behavioral dependencies are another consideration. Interactive forecasting and simulation studies explicitly infer agent relations to generate mutually consistent and responsive motions~\cite{Sun2022M2I,Sun2022InterSim}. Relation-based approaches distinguish agents that influence an interaction from those that respond, and condition motion generation on these dependencies~\cite{Sun2022M2I,Sun2022InterSim}. Road structure has also been incorporated through lane graphs and agent--map feature fusion to capture dependencies along the road network~\revadded{\cite{Liang2020LaneGCN,Gao2020VectorNet,Zhou2022HiVT}}. However, encoding map information does not necessarily determine which agents exchange information. SMART, for example, incorporates map context while using a distance threshold to define agent--agent attention neighborhoods~\cite{Wu2024SMART}. On a structured road network, agents outside a spatial neighborhood may still require coordination where their downstream paths merge or cross. These potential dependencies may therefore be omitted from direct attention connections despite the availability of map features.

TAS therefore needs to account for both the coverage of infrequent but important motions within a finite vocabulary and potential interactions beyond spatial neighborhoods.

\section{Problem description and preliminaries}
\label{sec:problem-formulation}

 \revadded{In this section, we formulate the multi-agent traffic simulation problem and review how TAS represents motion and conditions token generation on agent relations. These definitions provide the basis for the motion and topology priors introduced in Sec.~\ref{sec:method}.}

\subsection{Problem description}

We consider multi-agent traffic simulation in a driving scene with $N$ dynamic agents and a high-definition map $\mathcal{M}$. For each agent $i \in \{1,\ldots,N\}$, the observed history is denoted as
$\mathbf{X}_i = \{\mathbf{x}_i^{-H+1}, \ldots, \mathbf{x}_i^{0}\}$,
where $H$ is the number of observed timesteps and $\mathbf{x}_i^{t}$ represents the dynamic state of agent $i$ at time $t$, such as position, heading, and velocity. The semantic type of agent $i$ is denoted by $c_i$. The goal is to generate future trajectories
$\mathbf{Y}_i = \{\mathbf{y}_i^{1}, \ldots, \mathbf{y}_i^{T}\}$
for all agents over a horizon of $T$ timesteps, conditioned on the observed histories and the map.

Trajectory prediction is commonly evaluated against recorded futures in a fixed scene~\revadded{\cite{Shi2022MTR,Nayakanti2022Wayformer,Zhou2023QCNet}}. In contrast, traffic simulation aims to model the joint future distribution of all agents:
\begin{equation}
p^{\ast}(\mathbf{Y}_{1:N} \mid \mathbf{X}_{1:N}, \mathcal{M}),
\end{equation}
where $\mathbf{X}_{1:N}=\{\mathbf{X}_1,\ldots,\mathbf{X}_N\}$ and $\mathbf{Y}_{1:N}=\{\mathbf{Y}_1,\ldots,\mathbf{Y}_N\}$. This joint formulation is essential because the behavior of one agent may depend on the generated behaviors of others~\revadded{\cite{Ngiam2022SceneTransformer,Girgis2022AutoBots,Yuan2021AgentFormer}}. A realistic simulator should therefore produce not only plausible marginal motion for each agent, but also coherent interaction patterns at the scene level.

\subsection{Tokenized autoregressive simulation}

Tokenized traffic simulators represent continuous future motion using a finite vocabulary of discrete motion tokens. Let $\mathcal{V}^{c}=\{\mathbf{v}^{c}_1,\ldots,\mathbf{v}^{c}_{|\mathcal{V}^{c}|}\}$ denote the motion vocabulary for agent type $c$, such as vehicles, pedestrians, or cyclists. Each token $\mathbf{v}^{c}_m$ represents a short-horizon motion primitive, usually defined in an agent-centric coordinate frame so that it can be reused across scenes and agents.

Given a future trajectory $\mathbf{Y}_i$, the trajectory is divided into $K$ temporal segments, where each segment contains $\tau$ timesteps and $T=K\tau$. A tokenization function $q(\cdot)$ assigns each continuous segment to a discrete token index, typically by selecting the closest vocabulary element under a trajectory distance or reconstruction criterion:
\begin{equation}
z_i^k =
    q\left(
        \phi_i^k\left(\mathbf{y}_i^{(k-1)\tau+1:k\tau}\right);
        \mathcal{V}^{c_i}
    \right),
    \quad k=1,\ldots,K,
\end{equation}
where $\phi_i^k(\cdot)$ transforms the segment into the agent-centric coordinate frame used by the vocabulary, and $z_i^k \in \{1,\ldots,|\mathcal{V}^{c_i}|\}$ denotes the token assigned to the $k$-th future segment.

After tokenization, multi-agent simulation can be formulated as autoregressive generation over future motion segments. Let $\mathbf{Z}^{k}_{1:N}=\{z_1^k,\ldots,z_N^k\}$ denote the set of tokens for all agents at segment $k$. A tokenized model predicts the next motion token for each valid agent based on previously generated segments:
\begin{equation}
\begin{split}
    &p_{\theta}(\mathbf{Z}_{1:N}^{1:K} \mid \mathbf{X}_{1:N}, \mathcal{M}, \mathbf{A})
    \\
    &\quad = \prod_{k=1}^{K}\prod_{i=1}^{N}
    p_{\theta}\bigl(z_i^{k}\mid\mathbf{Z}_{1:N}^{<k},
    \mathbf{X}_{1:N},\mathcal{M},\mathbf{A}\bigr),
\end{split}
\end{equation}
where $\mathbf{Z}_{1:N}^{<k}=\{\mathbf{Z}_{1:N}^{1},\ldots,\mathbf{Z}_{1:N}^{k-1}\}$ denotes the previously generated motion tokens. This notation follows the common implementation in tokenized traffic models: logits are evaluated for all valid agent-token positions at a future segment, while temporal causality is imposed across segments. The agent--agent attention mask $\mathbf{A}$ controls which agent relations are available when predicting the next segment of motion tokens.

 \revadded{During inference, tokens are sampled autoregressively and decoded back into continuous motion segments using their corresponding vocabulary entries. These segments are then transformed to the scene coordinate frame and composed over time to obtain complete future trajectories.  TopoKin introduces its motion prior through the type-specific vocabulary $\mathcal{V}^{c}$ and its topology prior through the agent--agent attention mask $\mathbf{A}$, while retaining the autoregressive factorization.}

\section{Methodology}
\label{sec:method}

\begin{figure}[!t]
  \begin{center}
  \centerline{\includegraphics[width=0.47\textwidth]{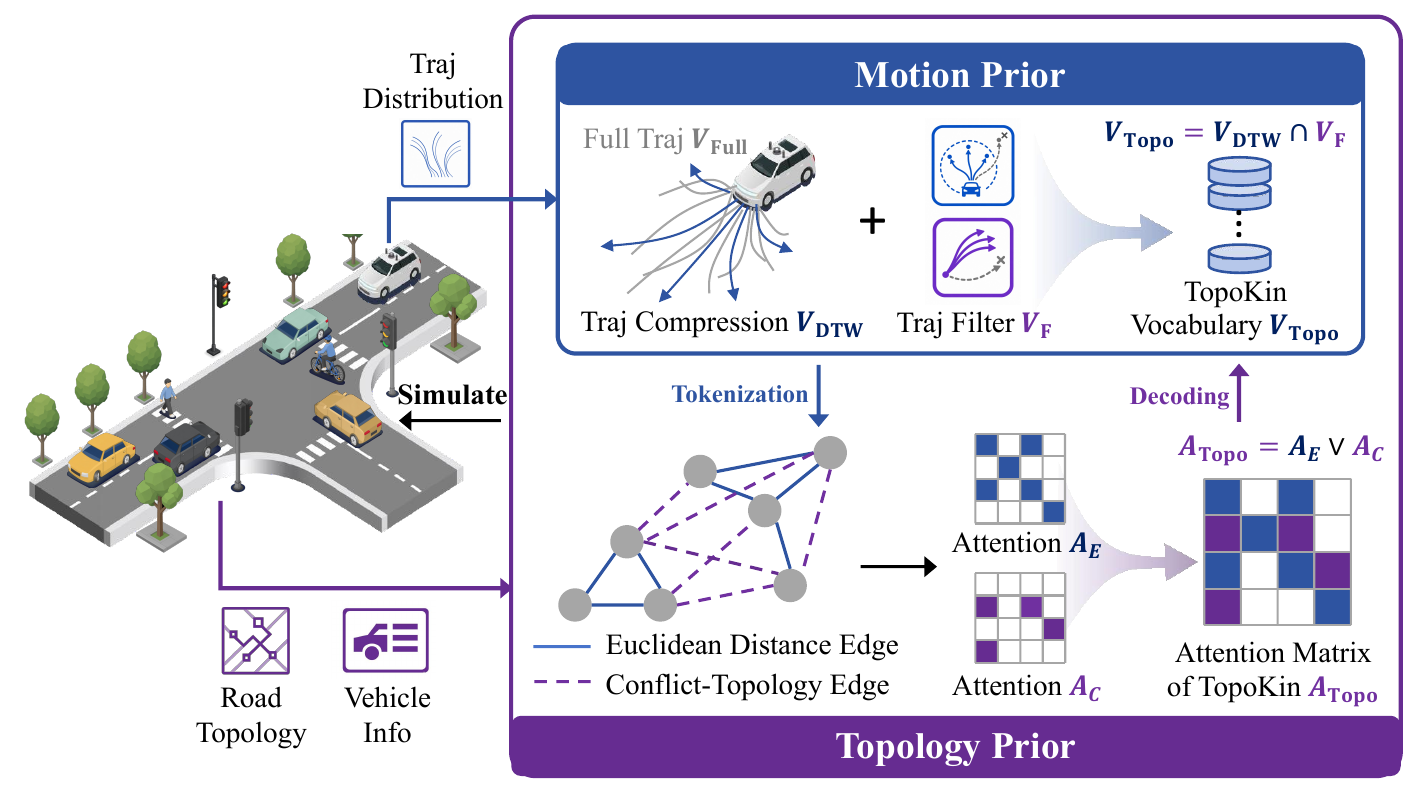}}
  \caption{ \revadded{Overview of TopoKin. The motion prior constructs a refined vocabulary shared by tokenization and decoding; the topology prior augments distance-based connections with potential conflict relations.}}
  \label{fig:topokin-framework}
  \end{center}
  
\end{figure}

 \revadded{Figure~\ref{fig:topokin-framework} summarizes how TopoKin introduces a motion prior and a topology prior into TAS. In the upper branch, motion candidates are compressed and filtered into a refined vocabulary shared by tokenization and decoding. In the lower branch, road topology and current agent states identify potential conflict relations that supplement distance-based connections. We first describe motion-vocabulary construction, then conflict-relation construction, and finally their integration into the simulator.}

\subsection[Motion prior: kinematics-aware vocabulary refinement]{ \revadded{Motion prior: kinematics-aware vocabulary refinement}}
\label{subsec:kinematic-tokenization}

 \revadded{The motion prior improves the set of motion alternatives available to TAS by refining the type-specific vocabulary. The refined vocabulary is shared by tokenization and decoding, so the prior affects both the training targets and the motions that can be composed during rollout.}

 \revadded{The refinement is motivated by an asymmetry in how a fixed-size vocabulary distributes reconstruction error. Because the original vocabulary is constructed by density-based clustering, most of its entries represent frequent, low-error maneuvers such as steady car-following. Rare but safety-relevant maneuvers—hard braking, sharp turns, avoidance—receive fewer entries and are forced onto poorly matched tokens, producing large errors precisely in the scenarios that matter most. The refinement redistributes this capacity: it adds rare maneuver variants, consolidates redundant frequent ones, and removes physically implausible candidates, so that the same number of tokens covers a wider range of behaviors at the cost of a small increase in error for common maneuvers.}
 
 \revadded{The construction comprises three steps: symmetry augmentation, DTW-based compression, and kinematic and shape-support filtering. Symmetry augmentation adds mirrored lateral maneuvers that are under-represented in data, compression consolidates near-duplicate frequent candidates to free capacity, and filtering removes candidates whose displacement exceeds type-specific kinematic bounds or that lack sufficient neighborhood support.}

We write a token of type $c$ as $\mathbf{v}_m^c\in\mathbb{R}^{\tau\times Q\times 2}$, where $\tau$ is the number of timesteps represented by one token and $Q$ is the number of geometric points stored at each timestep. In our implementation, each token contains $\tau=6$ frames and $Q=4$ points, corresponding to the four corners of the agent footprint in an agent-centric coordinate frame. For vocabulary refinement, we use the center trajectory obtained by averaging these four points at each timestep, while preserving the original corner-based token representation for motion decoding.

The first stage, \emph{symmetry augmentation}, improves the coverage of the motion vocabulary. In real-world trajectory data, the distribution of leftward and rightward maneuvers is often affected by traffic rules, road layouts, route choices, and finite-sample bias. As a result, one side of a maneuver may appear less frequently even when an analogous motion exists in the opposite lateral direction. For short-horizon primitives represented in an agent-centric frame, many lateral behaviors admit such a symmetric counterpart. TopoKin therefore augments the vocabulary through a left--right transformation, reducing the dependence of the discrete motion space on this empirical imbalance.

For a point $(x,y)$ in a token, the flipped point is obtained by reflecting the lateral coordinate:
\begin{equation}
\mathrm{Flip}(x,y)=(x,-y).
\end{equation}
The same transformation is applied to all timesteps and all geometric points of the token. For each agent type $c$, the augmented vocabulary is defined as
\begin{equation}
\mathcal{V}_{\mathrm{aug}}^{c}
=
\mathcal{V}^{c}
\cup
\{\mathrm{Flip}(\mathbf{v})
\mid
\mathbf{v}\in\mathcal{V}^{c}\}.
\end{equation}
Because the transformation is performed in the agent-centric coordinate frame, it preserves longitudinal progress and speed magnitude while reversing the lateral direction of the maneuver. The augmentation thus derives new candidates from observed primitives under a consistent geometric transformation, rather than introducing unconstrained synthetic trajectories.

The second stage, \emph{DTW-based compression}, compresses near-duplicate candidates after augmentation. Directly retaining all mirrored candidates would enlarge the discrete action space and introduce similar motion primitives. TopoKin therefore uses FastDTW, an efficient approximation to dynamic time warping, to compare the temporal shapes of short-horizon primitives \cite{Salvador2007FastDTW}.

For each token $\mathbf{v}_m^{c}$, we first derive its center trajectory by averaging the geometric footprint points at each timestep:
\begin{equation}
\mathbf{p}_{m,t}^{c}
=
\frac{1}{Q}
\sum_{q=1}^{Q}
\mathbf{v}_{m,t,q}^{c},
\quad t=1,\ldots,\tau.
\end{equation}
The resulting center trajectory is denoted as
\begin{equation}
\mathbf{p}_m^{c}
=
\{\mathbf{p}_{m,1}^{c},\ldots,\mathbf{p}_{m,\tau}^{c}\}.
\end{equation}
We then compute the pairwise shape distance between tokens as
\begin{equation}
D_{mn}^{c}
=
D_{\mathrm{DTW}}
\left(
\mathbf{p}_m^{c},
\mathbf{p}_n^{c}
\right),
\end{equation}
where $D_{\mathrm{DTW}}(\cdot,\cdot)$ denotes the FastDTW distance with Euclidean pointwise cost and compares temporal evolution rather than only endpoints.

Average-linkage hierarchical clustering is performed on $D_{mn}^{c}$. From each cluster, TopoKin selects an existing token from the augmented vocabulary as its representative.   \revadded{Each representative retains the original corner-based token format.}

Compared with endpoint-based compression, DTW-based compression better distinguishes primitives with similar start and end positions but different temporal evolution. For example, a gradual lateral drift and a sharper lateral maneuver may terminate at similar locations, yet they correspond to different interaction behaviors and should not be treated as identical motion primitives.

The third stage, \emph{kinematic and shape-support filtering}, introduces type-specific motion priors and removes isolated representatives. Because the vocabulary is repeatedly composed during rollout, we first screen each representative by the net displacement of its center trajectory,
\begin{equation}
d_m^c
=
\left\|
\mathbf{p}_{m,\tau}^{c}
-
\mathbf{p}_{m,1}^{c}
\right\|_2 .
\end{equation}
\begin{equation}
d_m^c
\le
d_{\max}^{c},
\end{equation}
where $d_{\max}^{c}$ is a type-specific displacement bound. This is a lightweight reachability screen rather than a complete dynamics model; higher-order quantities such as path length, curvature, acceleration, and yaw rate are left to future extensions of the same interface. We additionally remove representatives with weak local support in trajectory-shape space. For representative $\mathbf{v}_m^c$, let $\mathcal{N}_{K_{\mathrm{nn}}}(m)$ denote its $K_{\mathrm{nn}}$ nearest neighbors under DTW distance. Its shape-isolation score is
\begin{equation}
\rho_m^c
=
\frac{1}{K_{\mathrm{nn}}}
\sum_{n\in\mathcal{N}_{K_{\mathrm{nn}}}(m)}
D_{\mathrm{DTW}}
\left(
\mathbf{p}_m^c,
\mathbf{p}_n^c
\right).
\end{equation}
Tokens with $\rho_m^c>\eta_{\rho}^{c}$ are treated as weakly supported outliers and removed, where $\eta_{\rho}^{c}$ is the type-specific mean isolation score plus $\alpha_{\rho}$ standard deviations. Type-valid candidates are then used to restore the target size. The resulting vocabulary is denoted by $\widetilde{\mathcal{V}}^{c}$, with $|\widetilde{\mathcal{V}}^{c}|=M$. \revadded{ Algorithm~\ref{alg:vocab} summarizes the construction of $\widetilde{\mathcal{V}}^{c}$.}

\begin{algorithm}[!t]
\caption{Kinematic-constrained tokenization through vocabulary refinement}
\label{alg:vocab}

\KwIn{Original vocabularies $\{\mathcal{V}^{c}\}_{c\in\mathcal{C}_{\mathrm{type}}}$; target size $M$; type-specific displacement bounds $\{d_{\max}^{c}\}_{c\in\mathcal{C}_{\mathrm{type}}}$; support-neighbor count $K_{\mathrm{nn}}$; isolation multiplier $\alpha_{\rho}$}
\KwOut{Refined vocabularies $\{\widetilde{\mathcal{V}}^{c}\}_{c\in\mathcal{C}_{\mathrm{type}}}$ with $|\widetilde{\mathcal{V}}^{c}|=M$}

\ForEach{agent type $c\in\mathcal{C}_{\mathrm{type}}$}{

    $\mathcal{V}_{\mathrm{aug}}^{c}
    \leftarrow
    \mathcal{V}^{c}
    \cup
    \{\mathrm{Flip}(\mathbf{v}) \mid \mathbf{v}\in\mathcal{V}^{c}\}$\;

    Compute center trajectories $\{\mathbf{p}_m^c\}$ for all tokens in $\mathcal{V}_{\mathrm{aug}}^{c}$ by averaging footprint points\;

    Compute pairwise DTW distances $D_{mn}^{c}$ between center trajectories\;

    Perform hierarchical clustering based on $D_{mn}^{c}$ and obtain an ordered list $\mathcal{R}^{c}$ containing cluster representatives followed by replacement candidates from the augmented vocabulary\;

    $\mathcal{V}_{\mathrm{feas}}^{c}\leftarrow \emptyset$\;

    Compute DTW-neighborhood support scores $\{\rho_m^c\}$ for all tokens in $\mathcal{R}^c$ using $K_{\mathrm{nn}}$ nearest neighbors\;

    $\eta_{\rho}^{c}\leftarrow \mathrm{mean}(\{\rho_m^c\})+\alpha_{\rho}\mathrm{std}(\{\rho_m^c\})$\;

    \ForEach{$\mathbf{v}_m^c\in\mathcal{R}^{c}$}{

        Compute the net center-trajectory displacement $d_m^c
        =
        \left\|
        \mathbf{p}_{m,\tau}^{c}
        -
        \mathbf{p}_{m,1}^{c}
        \right\|_2$ \;
        \If{$d_m^c\le d_{\max}^{c}$ and $\rho_m^c\le\eta_{\rho}^{c}$}{
            Add $\mathbf{v}_m^c$ to $\mathcal{V}_{\mathrm{feas}}^{c}$\;
        }
        \If{$|\mathcal{V}_{\mathrm{feas}}^{c}|=M$}{
            \textbf{break}\;
        }
    }

    $\widetilde{\mathcal{V}}^{c}\leftarrow\mathcal{V}_{\mathrm{feas}}^{c}$\;
}

\Return{$\{\widetilde{\mathcal{V}}^{c}\}_{c\in\mathcal{C}_{\mathrm{type}}}$}\;

\end{algorithm}

\subsection[Topology prior: conflict-guided attention]{ \revadded{Topology prior: conflict-guided attention}}
\label{subsec:conflict-topology}

\revadded{With the motion vocabulary specified, the topology prior addresses which other agents should inform token prediction. Existing tokenized simulators select interacting agents by Euclidean distance: agents within a radius exchange information, those outside do not. This proximity criterion captures local interactions but misses agents who are spatially separated yet must coordinate because their downstream lanes merge or cross. The topology prior replaces this distance criterion with a road-connectivity criterion: two agents are connected not because they are close, but because their reachable downstream lanes share a conflict region. It is implemented through conflict-topology-guided attention, as illustrated by the lower branch of Fig.~\ref{fig:topokin-framework}.}

 \revadded{Distance-based masks provide useful coverage of local interactions, but agents outside one another's spatial neighborhood may still need to coordinate where their downstream lanes merge, cross, or enter a shared conflict region. The topology prior recovers such potential dependencies through a conflict mask derived from lane connectivity and lane-level conflict relations. The construction consists of agent--lane matching, candidate lane expansion, and lane conflict query.}

The first stage is \emph{agent--lane matching}. Let $\mathcal{T}_{\mathcal{M}}=(\mathcal{L},\mathcal{E}_{\mathrm{conn}})$ denote the directed lane topology extracted from the HD map, where $\mathcal{L}$ is the lane set and $\mathcal{E}_{\mathrm{conn}}$ describes directed lane connectivity. Lane-level conflicts are represented separately by $\mathcal{R}_{\mathrm{conf}}$. For agent $i$, let $\mathbf{r}_i$ denote its current position, and let $d(\mathbf{r}_i,\ell)$ be the minimum distance to the sampled centerline of lane $\ell$. We first form the set of geometrically compatible lanes,
\begin{equation}
\mathcal{L}_{i}^{\mathrm{match}}
=
\{\ell\in\mathcal{L}\mid d(\mathbf{r}_i,\ell)<\delta_d\},
\end{equation}
Among the eligible lanes, the backbone's lane-association routine selects $\ell_i$ using a joint distance-and-heading criterion: it considers both $d(\mathbf{r}_i,\ell)$ and the angular deviation between the agent's current heading and the local lane-centerline tangent. Thus, when multiple lanes fall within $\delta_d$, the selected lane is spatially close and directionally aligned with the agent's motion. Agents with $\mathcal{L}_{i}^{\mathrm{match}}=\emptyset$ are omitted from the topology branch and remain covered by the base attention graph. The distance threshold avoids forcing distant agents into lane-level conflict reasoning.

The second stage, \emph{candidate lane expansion}, traverses directed connections from $\ell_i$ to obtain a bounded set of downstream lane candidates. Two lanes are connected when the end point of the first and the start point of the second are within $\delta_{\mathrm{conn}}$ and their terminal directions differ by at most $\delta_{\mathrm{head}}$. Starting from $\ell_i$, breadth-first search retains lanes reachable within at most $H_{\mathrm{topo}}$ connection hops:
\begin{equation}
\mathcal{L}_i^{\mathrm{cand}}
=
\{\ell\in\mathcal{L}\mid h(\ell_i,\ell)\le H_{\mathrm{topo}}\},
\end{equation}
where $h(\ell_i,\ell)$ is the shortest directed hop distance. This expansion exposes downstream regions that may merge, diverge, or cross without committing to a single future route.

The third stage, \emph{lane conflict query}, determines whether two agents should be connected through the conflict-topology branch. Given the candidate lane set of each agent, TopoKin queries lane-level conflict relations in the map to identify agent pairs whose short-horizon lane candidates may enter mutually conflicting regions.

Let $\mathcal{R}_{\mathrm{conf}} \subseteq \mathcal{L}\times\mathcal{L}$ denote the lane-level conflict relation. A lane pair is marked as conflicting when their sampled centerlines approach within $\delta_{\mathrm{conf}}$.  \revadded{This geometry-based relation includes same-lane following as well as merging, diverging, and crossing configurations.} For agent $i$, the conflict lane set induced by its candidate lanes is
\begin{equation}
\mathcal{C}_i
=
\{\ell' \in \mathcal{L}
\mid
\exists \ell \in \mathcal{L}_i^{\mathrm{cand}},
\;
(\ell,\ell') \in \mathcal{R}_{\mathrm{conf}}\}.
\end{equation}
Here, $\mathcal{C}_i$ contains lanes that may conflict with at least one lane candidate of agent $i$ within the topological exploration range.

Given two agents $i$ and $j$, the conflict-topology mask is then defined as
\begin{equation}
\begin{split}
    \revadded{(\mathbf{A}_{\mathbf{C}})_{ij}} = \mathbf{1}\bigl[
    &\mathcal{C}_i\cap\mathcal{L}_j^{\mathrm{cand}}\neq\emptyset
    \vee\mathcal{C}_j\cap\mathcal{L}_i^{\mathrm{cand}}\neq\emptyset\bigr],
\end{split}
\end{equation}
where $\mathbf{1}[\cdot]$ is the indicator function, equal to one when the condition in brackets holds and zero otherwise. The two terms account for conflicts induced from either agent's lane candidates, avoiding dependence on an arbitrary source-target ordering of the lane-level relation.

The resulting mask supplies an interpretable set of conflict-induced edges to the agent--agent branch. An edge is activated only when the candidate lanes of the two agents contain a conflicting lane pair.   \revadded{The resulting conflict connections are combined with the original agent--agent graph to form the attention mask.}

Algorithm~\ref{alg:conflict-mask} summarizes the construction. Lane connectivity and conflicts depend only on the scenario map and can be computed once per scenario. Agent--lane association and the resulting conflict mask are state dependent; in our implementation, they are evaluated at the five-frame token interval and reused for the intervening frames.

\begin{algorithm}[!t]
\caption{Construction of the conflict-topology mask}
\label{alg:conflict-mask}

\KwIn{Agent positions $\{\mathbf{r}_i\}_{i=1}^{N}$; headings $\{\psi_i\}_{i=1}^{N}$; lane-level topology $\mathcal{T}_{\mathcal{M}}=(\mathcal{L},\mathcal{E}_{\mathrm{conn}})$; lane conflict relation $\mathcal{R}_{\mathrm{conf}}$; hop bound $H_{\mathrm{topo}}$; association threshold $\delta_d$}
\KwOut{Conflict-topology mask $\revadded{\mathbf{A}_{\mathbf{C}}}$}

Initialize $\revadded{\mathbf{A}_{\mathbf{C}}}\leftarrow \mathbf{0}_{N\times N}$\;
Initialize $m_i\leftarrow 0$, $\mathcal{L}_i^{\mathrm{cand}}\leftarrow \emptyset$, and $\mathcal{C}_i\leftarrow \emptyset$ for all agents\;

\For{$i=1$ \KwTo $N$}{
    $\mathcal{L}_{i}^{\mathrm{match}}\leftarrow\{\ell\in\mathcal{L}\mid d(\mathbf{r}_i,\ell)<\delta_d\}$\;

    \If{$\mathcal{L}_{i}^{\mathrm{match}}\neq\emptyset$}{
        $\ell_i\leftarrow\mathrm{Select}_{\mathrm{dist+head}}(\mathcal{L}_{i}^{\mathrm{match}})$\;
        $m_i\leftarrow 1$\;

        $\mathcal{L}_i^{\mathrm{cand}}
        \leftarrow
        \mathrm{BFS}(\ell_i;\mathcal{E}_{\mathrm{conn}},H_{\mathrm{topo}})$\;

        $\mathcal{C}_i
        \leftarrow
        \{\ell'\in\mathcal{L}
        \mid
        \exists \ell\in\mathcal{L}_i^{\mathrm{cand}},
        \;
        (\ell,\ell')\in\mathcal{R}_{\mathrm{conf}}\}$\;
    }
}

\For{$i=1$ \KwTo $N-1$}{
    \For{$j=i+1$ \KwTo $N$}{
        \If{$m_i=1$ and $m_j=1$}{
            \If{$\mathcal{C}_i\cap\mathcal{L}_j^{\mathrm{cand}}\neq\emptyset$
            or
            $\mathcal{C}_j\cap\mathcal{L}_i^{\mathrm{cand}}\neq\emptyset$}{
                $\revadded{(\mathbf{A}_{\mathbf{C}})_{ij}}\leftarrow 1$\;
                $\revadded{(\mathbf{A}_{\mathbf{C}})_{ji}}\leftarrow 1$\;
            }
        }
    }
}

\Return{$\revadded{\mathbf{A}_{\mathbf{C}}}$}\;
\end{algorithm}

\subsection{Dual-prior integration}
\label{subsec:dual-prior-integration}

 \revadded{The two priors meet in next-token prediction: the motion prior supplies the vocabulary used to assign training tokens and decode sampled tokens, while the topology prior supplies the relations through which agents exchange information. }

 \revadded{For \emph{tokenization}, the original type-specific vocabulary $\mathcal{V}^{c}$ is replaced by the refined vocabulary $\widetilde{\mathcal{V}}^{c}$ from Sec.~\ref{subsec:kinematic-tokenization}.  During training, the tokenization function in Sec.~\ref{sec:problem-formulation} is applied with $\widetilde{\mathcal{V}}^{c_i}$ for agent $i$, producing labels}
\begin{equation}
\widetilde{z}_i^k
    =
    q\left(
        \phi_i^k\left(\mathbf{y}_i^{(k-1)\tau+1:k\tau}\right);
        \widetilde{\mathcal{V}}^{c_i}
    \right).
\end{equation}
 \revadded{For \emph{agent--agent attention integration}, let $\mathbf{A}_{\mathbf{E}}\in\{0,1\}^{N\times N}$ denote the original model's distance-based agent--agent attention mask at the current tokenized scene frame. TopoKin augments this mask with the conflict-topology mask $\mathbf{A}_{\mathbf{C}}$ constructed from the current agent states in Sec.~\ref{subsec:conflict-topology}:}
\begin{equation}
\mathbf{A}^{\mathrm{TopoKin}}
    =
    \revadded{\mathbf{A}_{\mathbf{E}}}
    \lor
    \revadded{\mathbf{A}_{\mathbf{C}}},
\end{equation}
 \revadded{where $\lor$ denotes element-wise logical union. This construction preserves the original local relations and adds conflict-induced connections. The matrices in Fig.~\ref{fig:topokin-framework} specify binary connectivity; attention weights on the admitted connections remain learned by the backbone. In an agent--agent attention layer, $\mathbf{A}^{\mathrm{TopoKin}}$ is applied as an attention bias:}
\begin{equation}
B_{ij}^{\mathrm{TopoKin}}
    =
    \begin{cases}
    0, & A_{ij}^{\mathrm{TopoKin}}=1,\\
    -\infty, & A_{ij}^{\mathrm{TopoKin}}=0,
    \end{cases}
\end{equation}
so that masked agent pairs do not exchange information in the agent--agent branch. Other paths in spatio-temporal attention construction, including agent--map and agent-temporal attention, follow the original backbone design. The conflict-topology component thus augments the agent relations used by attention rather than replacing map representation learning.

Let $\widetilde{\mathbf{Z}}_{1:N}^{1:K}$ denote token labels obtained from the refined vocabularies. The training loss can be written as the standard negative log-likelihood over future token segments:
\begin{equation}
\begin{split}
    \mathcal{L}_{\mathrm{tok}} =
    &-\sum_{k=1}^{K}\sum_{i=1}^{N}\omega_i^k\log
    p_{\theta}\bigl(\widetilde{z}_i^k\mid
    \\
    &\quad\widetilde{\mathbf{Z}}_{1:N}^{<k},\mathbf{X}_{1:N},
    \mathcal{M},\mathbf{A}^{\mathrm{TopoKin}}\bigr).
\end{split}
\end{equation}
where $\omega_i^k\in\{0,1\}$ indicates whether the token label of agent $i$ at segment $k$ is valid and used for supervision.
During inference, the model samples token indices from the refined type-specific vocabulary,
\begin{equation}
\widehat{z}_i^k \in \{1,\ldots,|\widetilde{\mathcal{V}}^{c_i}|\}.
\end{equation}
 \revadded{During \emph{autoregressive token decoding}, each sampled token $\widehat{z}_i^k$ is decoded using the corresponding element in $\widetilde{\mathcal{V}}^{c_i}$. The decoded motion updates the agent state, and subsequent predictions use the resulting multi-agent scene. The vocabulary is constructed offline and remains fixed during rollout.   A simulator exposing both interfaces can use the complete framework; one exposing only compatible agent--agent attention can use the topology prior alone. TopoKin preserves the backbone's decoder architecture, token ordering, and next-token objective without auxiliary losses.}

\section{EXPERIMENTS}
\label{sec:experiments}

In this section, we first describe the experimental setup, then present the main results on the Waymo Open Motion Dataset (WOMD), followed by an ablation study that isolates the two priors, a transferability analysis across backbones, and a zero-shot distributional generalization evaluation.

\subsection{Experimental setup}

We evaluate TopoKin on WOMD and report the official Sim Agents metrics following the Waymo Open Sim Agents Challenge protocol~\cite{Ettinger2021WOMD,Montali2023WOSAC}. WOMD provides large-scale interactive driving scenarios with HD map annotations, making it suitable for evaluating map-conditioned multi-agent simulation. Unlike open-loop trajectory prediction, the Sim Agents benchmark evaluates whether simulated agents reproduce realistic behavior distributions during rollout, which is consistent with the objective of TopoKin.

The primary metrics include the Realism Meta Metric (RMM), Speed Likelihood, Time-to-Collision Likelihood (TTC Likelihood), and minimum Average Displacement Error (minADE). RMM serves as the main aggregate realism score. Speed Likelihood evaluates alignment with recorded speed profiles, while TTC Likelihood evaluates alignment in time-to-collision statistics. minADE is reported as a complementary trajectory-level metric that measures the closest displacement error between generated samples and recorded trajectories. Together, these metrics evaluate both distributional realism and trajectory-level quality.

We use SMART as the primary backbone because it is a representative tokenized decoder-only traffic simulation model with an explicit motion-token formulation and competitive performance on the WOMD Sim Agents benchmark~\cite{Wu2024SMART}. For the main comparison, SMART and TopoKin-SMART are trained on WOMD for 32 epochs under the same data split, training schedule, and sampling protocol. Both variants use the same nominal $M=2048$-entry type-specific output interface. They observe 11 frames and roll out 80 future frames at 10 Hz; validation uses 32 closed-loop rollouts and top-5 sampling with temperature 1.0. Unless otherwise specified, we retain the SMART architecture and optimization configuration, including its sparse attention graph, and train on eight NVIDIA A800 GPUs with seed 817.

Finally, we evaluate zero-shot distributional generalization by applying SMART and TopoKin-SMART to a combined scenario set constructed from highD, SinD, INTERACTION, and CitySim. We compare the Jensen--Shannon (JS) divergence between generated and real behavior distributions across the reported statistics, where lower JS divergence indicates better distributional alignment.

\subsection{Main results on WOMD}

Table~\ref{tab:comparison} reports the main results on the WOMD Sim Agents benchmark. We compare TopoKin-SMART with the SMART backbone and representative learned traffic simulators under the official Sim Agents metrics. Results for methods without a cited public paper are reproduced from the WOSAC leaderboard~\cite{Waymo2025Leaderboard}. The paired SMART and TopoKin-SMART rows form the primary controlled comparison, while the remaining entries place this increment within broader benchmark progress across systems with different training strategies.

\begin{table}[!t]
\caption{Main results on the WOMD Sim Agents benchmark.}
\centering
\setlength{\tabcolsep}{2pt}
\renewcommand{\arraystretch}{1.08}
\small
\begin{lrbox}{\TopoKinTableBox}
\begin{tabular*}{\columnwidth}{@{\extracolsep{\fill}}l|cccc@{}}
\toprule
\textbf{Method}  & \textbf{RMM$\uparrow$} & \makecell{Speed\\Lik.$\uparrow$} & \makecell{TTC\\Lik.$\uparrow$} & minADE$\downarrow$ \\
\midrule
CogniBOT V1.5  & \textbf{0.6288} & 0.1724 & 0.7885 & N/A   \\
TrafficBots V1.5~\cite{Zhang2023TrafficBots}  & \textbf{0.6987} & 0.3361 & 0.8209 & 1.8824   \\
VBD~\cite{Huang2024VBD}  & \textbf{0.7200} & 0.3591 & 0.8152 & 1.4743   \\
GUMP~\cite{Hu2024GUMP} & \textbf{0.7431} & 0.3567 & 0.8276 & 1.6041  \\
BehaviorGPT~\cite{Zhou2024BehaviorGPT} & \textbf{0.7472} & 0.3615 & 0.8307 & 1.4147  \\
\cellcolor{green!5}SMART~\cite{Wu2024SMART} & \cellcolor{green!5}\textbf{0.7511} & \cellcolor{green!5}0.3645 & \cellcolor{green!5}0.8318 & \cellcolor{green!5}1.5450 \\
MDG~\cite{Huang2025MDG} & \textbf{0.7565} & 0.3762 & 0.8329 & 1.4117  \\
FDrive-tiny & \textbf{0.7584} & 0.3661 & 0.8365 & 1.4475  \\
\cellcolor{blue!5}TopoKin-SMART  & \cellcolor{blue!5}\makecell{\textbf{0.7589}\\{\footnotesize (+1.0\%)}} & \cellcolor{blue!5}\makecell{0.3679\\{\footnotesize (+0.9\%)}} & \cellcolor{blue!5}\makecell{0.8299\\{\footnotesize (-0.2\%)}} & \cellcolor{blue!5}\makecell{1.3841\\{\footnotesize (-10.4\%)}} \\
CATK~\cite{Zhang2024CATK} & \textbf{0.7635} & 0.3854 & 0.8350 & 1.3206  \\

SMART-RLFTSim~\cite{Ahmadi2025RLFTSim} & \textbf{0.7857} & 0.3837 & 0.8292 & 1.3252 \\
SMART-DecompGAIL~\cite{Guo2026DecompGAIL} & \textbf{0.7864} & 0.3787 & 0.8292 & 1.4209  \\
\bottomrule
\end{tabular*}
\end{lrbox}
\typeout{TOPOKIN-TABLE tab:comparison width=\the\wd\TopoKinTableBox; column=\the\columnwidth}
\usebox{\TopoKinTableBox}
\label{tab:comparison}
\end{table}

\begin{figure}[!t]
  \centering
  \includegraphics[width=0.42\textwidth]{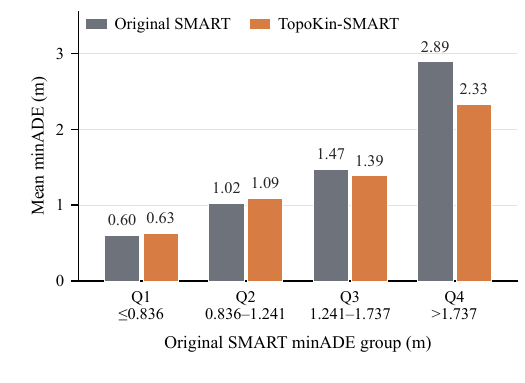}
    \vspace{-0.5cm}
  \caption{\revadded{Mean scene-level minADE across groups defined by Original SMART's reference error.}}
  \label{fig:minade-quartiles}
\end{figure}

\begin{figure*}[!t]
  \begin{center}
  \centerline{\includegraphics[width=0.93\textwidth]{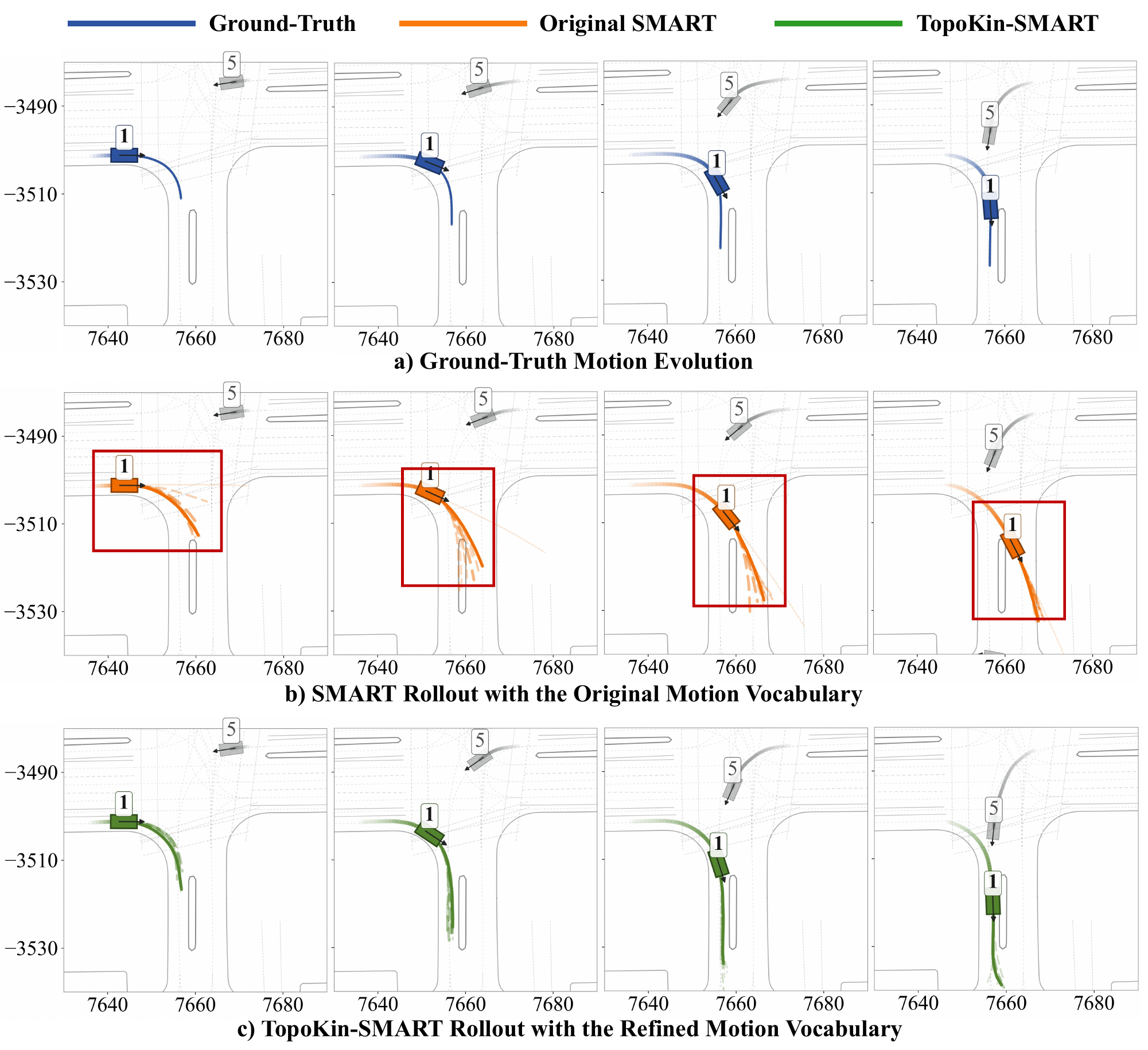}}
  \caption{Trajectory comparison of agent~1: (a) ground truth, (b) SMART with the original motion vocabulary, and (c) TopoKin-SMART with the refined motion vocabulary. The selected continuation and top-eight token alternatives are shown in (b) and (c).}\label{fig:topokin-compare}
  \end{center}
  
\end{figure*}

\begin{figure*}[!t]
  \begin{center}
  \centerline{\includegraphics[width=0.94\textwidth]{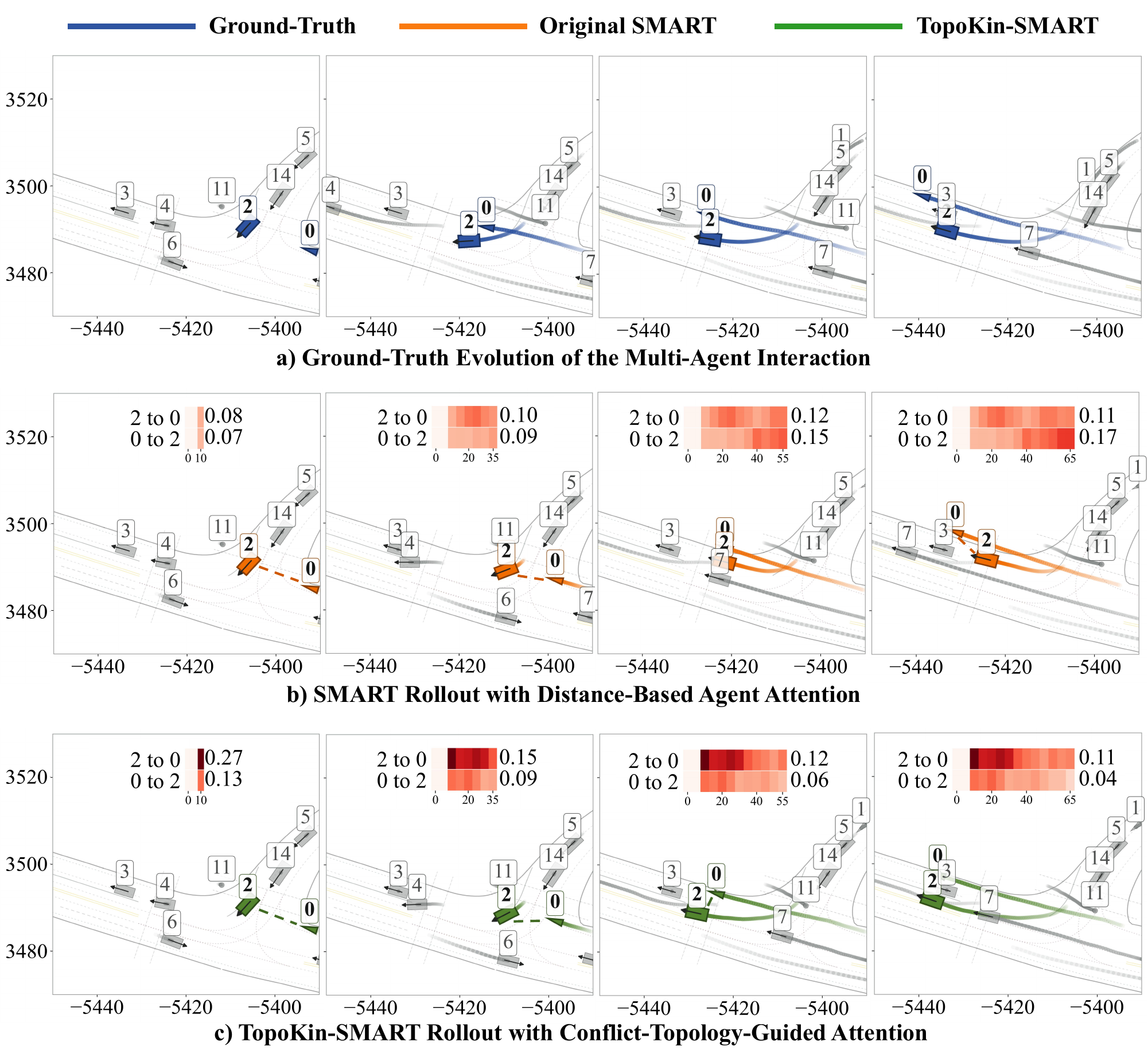}}
  \caption{Qualitative interaction comparison among (a) the ground-truth multi-agent evolution, (b) the SMART rollout with distance-based agent--agent attention, and (c) the TopoKin-SMART rollout with conflict-topology-guided attention over four successive timestamps. TopoKin-SMART better matches the coordinated motion of agents 0 and 2 around their shared lane-level conflict region. In (b) and (c), ``2 to 0'' denotes agent 2 attending to agent 0, with the reverse direction shown by ``0 to 2''; darker cells indicate larger weights, and the values on the right report the current-timestamp attention.}\label{fig:topokin-interaction-compare}
  \end{center}
  
\end{figure*}

Table~\ref{tab:comparison} shows that TopoKin-SMART improves the SMART backbone from 0.7511 to 0.7589 in RMM, corresponding to an absolute gain of 0.0078 and a relative improvement of about 1.0\%. It also improves Speed Likelihood by 0.9\% and reduces minADE by 10.4\%. The component ablation below associates the minADE reduction primarily with kinematic-constrained tokenization, which changes the discrete motion vocabulary used for token prediction and decoding.  Whether the same priors remain useful with a stronger training scheme is examined through CATK in the transfer study below.

\revadded{To complement the motion-coverage analysis, we further assess TopoKin's performance on scenes that are challenging for the baseline to reproduce. We conduct an additional evaluation on 400 paired WOMD scenes and divide them into four groups of 100 according to Original SMART's scene-level minADE. As shown in Fig.~\ref{fig:minade-quartiles}, although TopoKin-SMART slightly increases minADE in the two lower-error groups, it reduces mean minADE by 5.9\% and 19.4\% in the two higher-error groups, respectively. This pattern is consistent with the design intent of the motion-vocabulary refinement: by redistributing capacity toward under-represented maneuvers, the largest gains appear in scenes where the original vocabulary's reconstruction error is highest, while scenes already well-covered by the baseline see little change.}

Figure~\ref{fig:topokin-compare} illustrates how motion-vocabulary refinement affects closed-loop turn execution. In the ground truth, agent 1 completes the turn while remaining within the drivable lane around the central traffic island. With the original SMART vocabulary, the agent initially follows the turn, but the displayed top-eight alternatives provide insufficient right-turn curvature. When these locally biased motions are composed autoregressively, the turning error accumulates across the rollout and eventually carries the vehicle into the opposing lane. TopoKin-SMART uses a refined vocabulary constructed through symmetry augmentation, DTW-based compression, and kinematic and shape-support filtering. Symmetry augmentation supplements mirrored lateral motions, while the subsequent refinement consolidates near-duplicates and removes unsupported primitives, improving coverage of valid high-curvature right-turn motions at fixed vocabulary cardinality. Accordingly, none of the displayed top-eight alternatives leaves the drivable road during the turn, and the selected rollout remains close to the recorded motion. At the final timestamp, the alternatives also span distinct left- and right-turn continuations as the agent exits the narrow road.

Figure~\ref{fig:topokin-interaction-compare} provides a complementary interaction-level example. Agents 0 and 2 approach a shared lane-level conflict region along different paths. For reference, the ground truth shows a coordinated traversal of the shared conflict region. Under SMART, however, the two agents initially receive little attention from one another, and their coupling becomes stronger only as their Euclidean distance decreases. The resulting interaction is poorly coordinated, eventually pushing agent 0 beyond the road boundary. By contrast, TopoKin-SMART assigns stronger bidirectional attention before the agents become spatially close because their downstream lanes already form a conflict relation. The attention then decreases after they pass the conflict point, and both agents complete the interaction within the drivable area. Thus, conflict-topology-guided attention aligns the timing of information exchange with the evolution of the lane-level conflict, instead of allowing it to be determined solely by instantaneous proximity.

\subsection{Ablation study}

To isolate the two priors, Table~\ref{tab:ablation} compares the SMART baseline with conflict-topology-guided attention only, kinematic-constrained tokenization only, and the complete framework. All variants in this controlled study use the same 10\% WOMD training split and are trained for 10 epochs; the table is therefore interpreted through within-setting comparisons rather than against the full-data benchmark in Table~\ref{tab:comparison}.

\begin{table}[!t]
\caption{Ablation study of TopoKin under the reduced-data setting (10\% of the training data; 10 epochs). Conflict Attn. and Kin. Token. denote conflict-topology-guided attention and kinematic-constrained tokenization, respectively.}
\centering
\setlength{\tabcolsep}{2pt}
\renewcommand{\arraystretch}{1.08}
\small
\begin{lrbox}{\TopoKinTableBox}
\begin{tabular*}{\columnwidth}{@{\extracolsep{\fill}}cc|cccc@{}}
\toprule
\multicolumn{2}{c|}{\textbf{Component}}  & \multirow{2}{*}{\textbf{RMM$\uparrow$}} & \multirow{2}{*}{\textbf{\makecell{Speed\\Lik.$\uparrow$}}} & \multirow{2}{*}{\textbf{\makecell{TTC\\Lik.$\uparrow$}}} & \multirow{2}{*}{\textbf{minADE$\downarrow$}} \\
\makecell{Conflict\\Attn.} & \makecell{Kin.\\Token.} & & & &\\
\midrule
- & - & \textbf{0.7443} & 0.3426 & 0.8293 & 0.3628   \\
\checkmark & - & \makecell{\textbf{0.7473}\\{\footnotesize (+0.40\%)}} & \makecell{0.3609\\{\footnotesize (+5.34\%)}} & \makecell{0.8293\\{\footnotesize (+0.00\%)}} & \makecell{0.3555\\{\footnotesize (-2.00\%)}}   \\
- & \checkmark & \makecell{\textbf{0.7493}\\{\footnotesize (+0.67\%)}} & \makecell{0.3457\\{\footnotesize (+0.90\%)}} & \makecell{0.8326\\{\footnotesize (+0.39\%)}} & \makecell{0.3243\\{\footnotesize (-10.61\%)}}   \\
\cellcolor{blue!5}\checkmark & \cellcolor{blue!5}\checkmark  & \cellcolor{blue!5}\makecell{\textbf{0.7499}\\{\footnotesize (+0.75\%)}} & \cellcolor{blue!5}\makecell{0.3588\\{\footnotesize (+4.72\%)}} & \cellcolor{blue!5}\makecell{0.8338\\{\footnotesize (+0.54\%)}} & \cellcolor{blue!5}\makecell{0.3156\\{\footnotesize (-13.01\%)}}  \\
\bottomrule
\end{tabular*}
\end{lrbox}
\typeout{TOPOKIN-TABLE tab:ablation width=\the\wd\TopoKinTableBox; column=\the\columnwidth}
\usebox{\TopoKinTableBox}
\label{tab:ablation}
\end{table}

Within this shared data and training budget, conflict-topology-guided attention improves RMM by 0.40\% and Speed Likelihood by 5.34\%. The result associates access to lane-level conflicts during token prediction with improved speed behavior in yielding, merging, and crossing situations. Kinematic-constrained tokenization produces the largest single-component minADE reduction, 10.61\%, consistent with changing the motion primitives used for token prediction and decoding.

When both components are used, TopoKin achieves the best RMM, TTC Likelihood, and minADE among all variants, with a 0.75\% RMM gain and a 13.01\% minADE reduction over the baseline. Although the conflict-only variant obtains the highest Speed Likelihood, the full model preserves most of this improvement while producing better TTC Likelihood and minADE.  \revadded{The two priors therefore act on complementary structures: the motion prior refines the vocabulary shared by tokenization and decoding, while the topology prior expands the agent relations available to attention.} Their combination provides the best aggregate balance in this controlled setting.

\begin{figure*}[!t]
  \begin{center}
  \centerline{\includegraphics[width=0.94\textwidth]{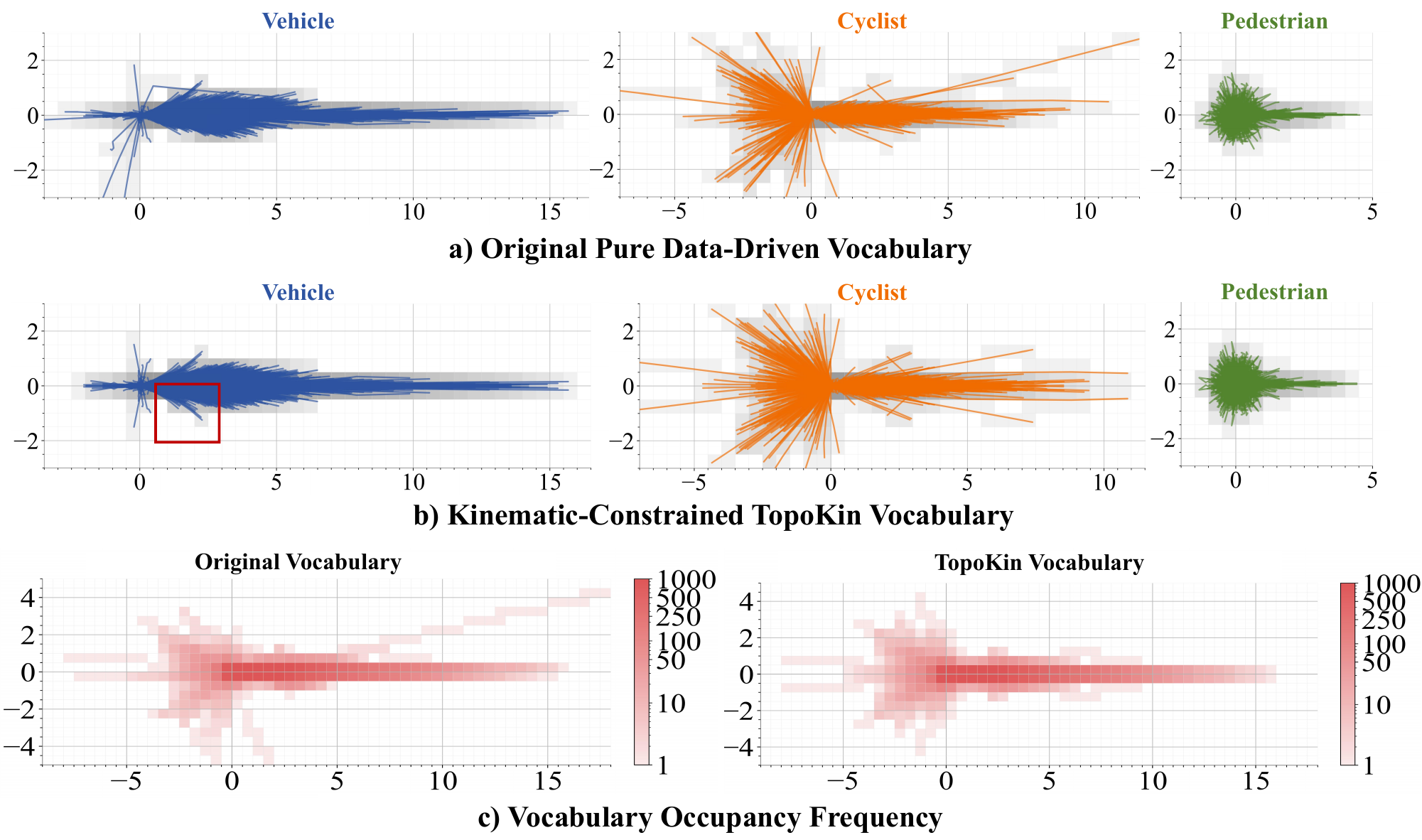}}
  \caption{Comparison of the original and TopoKin-refined motion vocabularies: (a) original trajectories, (b) refined trajectories at unchanged token cardinality, and (c) motion-token occupancy-frequency distributions.}\label{fig:topokin-vocab}
  \end{center}
  
\end{figure*}

Figure~\ref{fig:topokin-vocab} makes the effect of vocabulary refinement visible. Figure~\ref{fig:topokin-vocab}(a) contains isolated or atypical short-horizon trajectories inherited from purely data-driven token construction. In Fig.~\ref{fig:topokin-vocab}(b),  \revadded{the motion prior replaces these patterns} with refined representatives while retaining the nominal 2048-entry interface for each agent type. In particular, the red box highlights high-curvature right-turn vehicle primitives that are sparsely covered by the original vocabulary but better represented after refinement. This coverage supplies the road-compliant turning alternatives observed in Fig.~\ref{fig:topokin-compare}. Figure~\ref{fig:topokin-vocab}(c) compares the resulting occupancy frequencies, illustrating how the refinement redistributes token use across motion patterns and provides more even visual coverage of opposite lateral motions for the displayed vehicle and cyclist tokens.

\begin{figure*}[!t]
  \begin{center}
  \centerline{\includegraphics[width=0.94\textwidth]{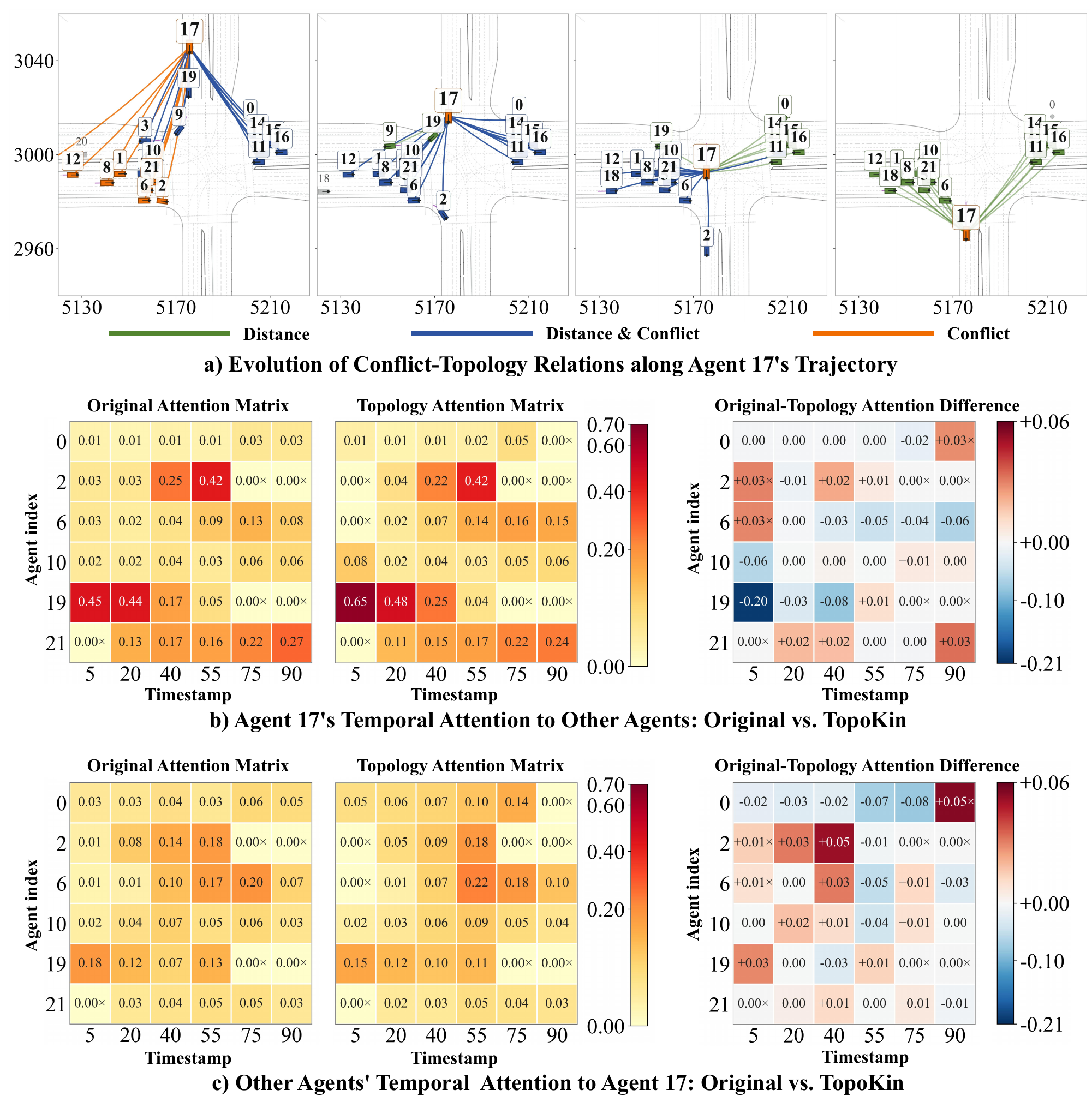}}
  \caption{Conflict-topology-guided attention around agent 17: (a) relation evolution along its trajectory, (b) its temporal attention to surrounding agents, and (c) surrounding agents' temporal attention to it. Difference maps report Original minus TopoKin attention.}\label{fig:topokin-conflict}
  \end{center}
  
\end{figure*}

Figure~\ref{fig:topokin-conflict} visualizes conflict-topology-guided attention at both the relation-construction and learned-attention levels. Figure~\ref{fig:topokin-conflict}(a) shows how the relations around agent 17 evolve as it traverses the intersection. Green, orange, and blue edges denote relations induced only by spatial proximity, only by lane-level conflict topology, and by both, respectively. Potential conflict partners can therefore enter the attention graph before reaching the distance-based neighborhood, while the resulting relations evolve as agent 17 approaches and passes through the conflict region.

Figure~\ref{fig:topokin-conflict}(b) reports the attention assigned by agent 17 to surrounding agents, indicating which agents contribute to its feature update. At timestamps 5, 20, and 40, TopoKin increases the attention to agent 19 over SMART by 0.20, 0.04, and 0.08, respectively. Agent 19 travels along the same lane as agent 17 and directly affects its motion until completing the right turn, after which its attention weight decreases. Meanwhile, as the potential right-turn trajectory of agent 6 becomes conflicting with agent 17, TopoKin assigns consistently higher attention to agent 6 from timestamp 40 onward, with the gain reaching 0.07 at timestamp 90.

Similar stage-specific adjustment appears in Fig.~\ref{fig:topokin-conflict}(c), which reports how strongly surrounding agents attend to agent 17 and thus reflects the influence of agent 17 on their feature updates. For agent 6, this attention increases by 0.05 at timestamp 55 and by 0.03 at timestamp 90. Taken together, the two directions show that TopoKin does not uniformly amplify all interactions. Instead, the added conflict relations are associated with a dynamic redistribution of bidirectional attention among relevant participants as the conflict evolves.

\subsection{Transferability across backbones}
Table~\ref{tab:transfer} evaluates the transferability of TopoKin under the reduced-data controlled setting. We consider two additional backbones: CATK, which is a strong tokenized traffic model based on closed-loop supervised fine-tuning, and TrafficBots, which represents a different class of learned traffic simulators without a decoder-only motion-token vocabulary. Among the higher-performing tokenized models in Table~\ref{tab:comparison}, CATK provides a released implementation that exposes both structural interfaces required by TopoKin; we therefore transfer the complete framework to CATK. TrafficBots exposes only a compatible agent--agent attention interface, so we transfer the conflict-topology component alone to examine  \revadded{whether the topology prior remains useful beyond tokenized motion generation.}

\begin{table}[!t]
\caption{Transferability of TopoKin under the reduced-data setting (10\% of the training data; 10 epochs). The asterisk indicates models trained or adapted under this setting; Conf. Attn. denotes conflict-topology-guided attention.}
\centering
\setlength{\tabcolsep}{2pt}
\renewcommand{\arraystretch}{1.08}
\small
\begin{lrbox}{\TopoKinTableBox}
\begin{tabular*}{\columnwidth}{@{\extracolsep{\fill}}l|cccc@{}}
\toprule
\textbf{Method}  & \textbf{RMM$\uparrow$} & \makecell{Speed\\Lik.$\uparrow$} & \makecell{TTC\\Lik.$\uparrow$} & minADE$\downarrow$ \\
\midrule
TrafficBots V1.5*  & \textbf{0.4941} & 0.0929 & 0.7518 & 3.3045   \\
\cellcolor{blue!5}\makecell[l]{TrafficBots V1.5\\+ Conf. Attn.*}  & \cellcolor{blue!5}\makecell{\textbf{0.5016}\\{\footnotesize (+1.5\%)}} & \cellcolor{blue!5}\makecell{0.0926\\{\footnotesize (-0.3\%)}} & \cellcolor{blue!5}\makecell{0.7519\\{\footnotesize (+0.01\%)}} & \cellcolor{blue!5}\makecell{3.3476\\{\footnotesize (+1.3\%)}} \\
CATK*  & \textbf{0.7540} & 0.3622 & 0.8293 & 0.2935   \\
\cellcolor{blue!5}TopoKin-CATK*  & \cellcolor{blue!5}\makecell{\textbf{0.7611}\\{\footnotesize (+0.9\%)}} & \cellcolor{blue!5}\makecell{0.3972\\{\footnotesize (+9.6\%)}} & \cellcolor{blue!5}\makecell{0.8352\\{\footnotesize (+0.7\%)}} & \cellcolor{blue!5}\makecell{0.2711\\{\footnotesize (-7.6\%)}}  \\
\bottomrule
\end{tabular*}
\end{lrbox}
\typeout{TOPOKIN-TABLE tab:transfer width=\the\wd\TopoKinTableBox; column=\the\columnwidth}
\usebox{\TopoKinTableBox}
\label{tab:transfer}
\end{table}

On CATK, TopoKin improves all reported metrics: RMM increases by 0.9\%, Speed Likelihood by 9.6\%, TTC Likelihood by 0.7\%, and minADE decreases by 7.6\%. These gains indicate that the two-interface formulation is not limited to the vanilla SMART backbone. Because CATK already exceeds TopoKin-SMART in Table~\ref{tab:comparison}, the matched CATK/TopoKin-CATK improvement shows that the priors complement a stronger closed-loop training strategy rather than merely compensating for limitations of the SMART baseline. The minADE reduction is consistent with the refined motion vocabulary, while the joint likelihood gains are consistent with the two components remaining useful after closed-loop supervised fine-tuning; the full-model comparison does not attribute those gains to either component alone.

For TrafficBots, adding conflict-topology-guided attention improves RMM by 1.5\%, while Speed Likelihood changes marginally and minADE increases by 1.3\%.    The result shows that the conflict-topology component can improve aggregate realism in a non-tokenized simulator, while its standalone effect is distinct from the full dual-prior design.

\subsection{Zero-shot distributional generalization}

The WOMD benchmark evaluates realism under the target simulation protocol. To further examine whether TopoKin improves motion statistics beyond the WOMD domain, we conduct a zero-shot distributional evaluation on trajectories combined from highD, SinD, INTERACTION, and CitySim~\cite{Krajewski2018highD,Zhan2019INTERACTION,Xu2022SinD,Zheng2022CitySim}. These datasets cover diverse road types and interaction contexts, including highways, signalized intersections, roundabouts, and urban conflict areas. No additional training is performed on these datasets, so the evaluation focuses on whether the learned simulator can produce motion statistics that remain plausible under cross-dataset distribution shifts.

\begin{table}[!t]
\caption{Zero-shot distributional evaluation on highD, SinD, INTERACTION, and CitySim. Lower Jensen--Shannon divergence indicates closer matching to real trajectory statistics.}
\centering
\setlength{\tabcolsep}{2pt}
\renewcommand{\arraystretch}{1.08}
\small
\begin{lrbox}{\TopoKinTableBox}
\begin{tabular*}{\columnwidth}{@{\extracolsep{\fill}}c|cc@{}}
\toprule
\textbf{Metric}  & SMART & TopoKin-SMART \\
\midrule
Linear speed & 0.1931 &  \textbf{0.1724} \\
Linear acceleration  & 0.0735  & \textbf{0.0670}  \\
Yaw rate & 0.1610 &  \textbf{0.1294} \\
Yaw acceleration & 0.1219 &  \textbf{0.1102} \\
Relative speed & \textbf{0.1361} &  0.1427 \\
Relative acceleration & 0.0728 &  \textbf{0.0693} \\
Relative distance & 0.1279 &  \textbf{0.1256} \\
TTC & \textbf{0.0833} &  0.0885 \\
\bottomrule
\end{tabular*}
\end{lrbox}
\typeout{TOPOKIN-TABLE tab:zeroshot width=\the\wd\TopoKinTableBox; column=\the\columnwidth}
\usebox{\TopoKinTableBox}
\label{tab:zeroshot}
\end{table}

 Compared with SMART, TopoKin-SMART reduces the divergence on six out of eight metrics, including linear speed, linear acceleration, yaw rate, yaw acceleration, relative acceleration, and relative distance. The largest changes occur in speed- and yaw-related statistics, which is consistent with refining the discrete motion vocabulary. Relative speed and TTC instead show slight increases in divergence, indicating that the cross-dataset benefit is broad but not uniform. Overall, the result provides complementary evidence that TopoKin improves several individual-motion and pairwise-interaction statistics without target-dataset adaptation.

\section{Conclusion}
\label{sec:conclusion}

\revadded{This paper presents TopoKin to address two structural limitations in tokenized multi-agent traffic simulation. First, a fixed-size vocabulary built by density-based clustering over-represents frequent maneuvers and under-represents rare safety-critical ones; the motion-vocabulary refinement redistributes this capacity, accepting small error increases in common maneuvers to achieve substantial reductions in challenging scenes (19.4\% minADE reduction in the highest-error quartile). Second, distance-based agent pairing misses coordination dependencies from road topology; the conflict-topology attention replaces it with a road-connectivity criterion that captures downstream merging and crossing relations. Both refinements preserve the backbone architecture and training objective, yet transfer across simulators (CATK, TrafficBots) and generalize to unseen datasets without additional training. The disproportionate gains in high-difficulty scenes suggest that for safety-critical simulation, how representation capacity is allocated matters more than how much capacity is available. Future work will investigate richer type-specific kinematic constraints and the temporal relevance of conflict relations during extended rollouts.}

\bibliographystyle{IEEEtran}
\bibliography{references}

\end{document}